\documentclass[conference]{IEEEtran}
\usepackage{fancyhdr}
\IEEEoverridecommandlockouts
\usepackage{cite}
\usepackage{amsmath,amssymb,amsfonts}
\usepackage{graphicx}
\usepackage{textcomp}
\usepackage{microtype}
\usepackage{subcaption}
\usepackage{multirow}
\usepackage{makecell}
\usepackage{booktabs} % for professional tables
\usepackage{threeparttable}
\usepackage{amsmath,amsfonts}
\usepackage[table]{xcolor}
\usepackage{tcolorbox}
\usepackage{array}
\usepackage{listings}
\usepackage[percent]{overpic} % lets us place (a)/(b) on images
\usepackage{algorithm}
\usepackage{algpseudocode}
\usepackage{hyperref}
\usepackage{cleveref}
\usepackage{afterpage}
\usepackage{placeins}
\usepackage{float}
\graphicspath{{figures/}}
\usepackage{sc26repro}
\usepackage{tagging}

\def\BibTeX{{\rm B\kern-.05em{\sc i\kern-.025em b}\kern-.08em
    T\kern-.1667em\lower.7ex\hbox{E}\kern-.125emX}}
\begin{document}

\title{LASSI-Verify: Adaptive Empirical Verification of LLM-Generated Parallel Scientific Code Transformations
%\thanks{Identify applicable funding agency here. If none, delete this.}
}

\author{
\IEEEauthorblockN{Matthew T. Dearing}
\IEEEauthorblockA{\textit{University of Illinois Chicago, USA} \\
mdear2@uic.edu}
\and
\IEEEauthorblockN{Xingfu Wu}
\IEEEauthorblockA{\textit{Argonne National Laboratory, USA} \\
xingfu.wu@anl.gov}
\\
\IEEEauthorblockN{Zhiling Lan}
\IEEEauthorblockA{\textit{University of Illinois Chicago, USA} \\
zlan@uic.edu}
\and
\IEEEauthorblockN{Valerie Taylor}
\IEEEauthorblockA{\textit{Argonne National Laboratory, USA} \\
vtaylor@anl.gov}
}

\begin{comment}
\author{
\IEEEauthorblockN{Matthew T. Dearing\IEEEauthorrefmark{1},
Xingfu Wu\IEEEauthorrefmark{2},
Zhiling Lan\IEEEauthorrefmark{1},
Valerie Taylor\IEEEauthorrefmark{2}}
\IEEEauthorblockA{\IEEEauthorrefmark{1}University of Illinois Chicago, USA \\
mdear2@uic.edu, zlan@uic.edu}
\IEEEauthorblockA{\IEEEauthorrefmark{2}Argonne National Laboratory, USA \\
xingfu.wu@anl.gov, vtaylor@anl.gov}
}
\end{comment}

\maketitle
\thispagestyle{fancy} \lhead{} \rhead{} \chead{} \lfoot{\footnotesize{ SC26 Workshops, November 15-20, 2026, Chicago, Illinois, USA \newline 979-8-3195-1221-5/26/\$31.00 \copyright 2026 IEEE}} \rfoot{} \cfoot{} \renewcommand{\headrulewidth}{0pt} \renewcommand{\footrulewidth}{0pt} 

\begin{abstract}
Large language models transform parallel scientific code faster than
humans can review. Existing pipelines accept transformations that
compile, run, and satisfy an LLM judge, none of which provides evidence for behavior
preservation, while whole-program formal proof remains impractical for
kernels lacking formal specifications. We present LASSI-Verify, a
work-in-progress adaptive empirical verification framework treating the
source's observable behavior as its specification and grounding
acceptance in three tiers: invariant assertions, observational
equivalence, and metamorphic relations. A seeded witness chain, added
after observing LLMs delete timed work to fabricate speedups, supplies
iteration-integrity evidence toward operational equivalence, and every
failure doubles as a repair signal. Because a verifier must itself be
verified, we grade benchmark checks before trusting them as oracles. In
preliminary results, the framework rejected all 13 oracle-detected
defects across 350 self-corrected variants of 16 HeCBench CUDA kernels,
while an LLM judge, reasoning over code text and output rather than
executed state, accepted three.
\end{abstract}


\section{Introduction}
\label{sec:intro}

As large language models demonstrate increasing capability at parallel
code transformation, from language translation to energy and runtime
refactoring, the gap between generation capability and verified
correctness has become the critical barrier to deploying these
workflows in high-performance computing. The verification challenge
itself is not new. Nearly a decade ago, the DOE HPC Correctness
Summit~\cite{hpcsummit2017} identified a correctness crisis driven by
heterogeneity, scale, and nondeterminism, and named barriers that
remain unresolved: the oracle problem, where programs pursuing new
science lack known expected results; the absence of formal
specifications for production scientific codes; and the intractability
of exhaustive verification for nondeterministic parallel systems. The
summit proposed that a trusted implementation could serve as a golden
model against which optimized variants are compared. LLM-based
transformation pipelines amplify the urgency of each of these
observations as automated systems can produce parallel code variants at
a pace no manual human review or ad hoc testing can accommodate.

The verification gap is concrete in current practice. Existing
pipelines accept a generated transformation when it compiles, executes
without error, and passes an LLM-as-a-judge screening~\cite{lassi2024,
lassiee2026}. None of these mechanisms provides systematic evidence of
behavior preservation. For example, code that compiles, runs, and appears
reasonable to a judge may harbor race conditions, numerical drift, or
subtle misuse that surfaces only under specific inputs. As generated
code improves in quality and becomes more consistently plausible, such defects become harder to detect by
inspection, and independent verification becomes more critical. With LLMs now able to generate parallel code effectively, the bottleneck becomes whether that code can be trusted.

This paper presents LASSI-Verify,\footnote{\url{https://github.com/SPEAR-UIC/LASSI-Verify}} an adaptive empirical verification
framework for LLM-generated parallel scientific code transformations, built on our LASSI pipeline~\cite{lassi2024, lassiee2026}, coupled with an evaluation methodology that enables verification of the
verifier itself. We present this work in progress: the three-tier design
is implemented and deployed, and an initial experiment provides preliminary evidence of its utility. Our contributions include:

\begin{itemize}
  \item \textbf{An adaptive empirical verification framework.} Three
  formal-methods-grounded tiers, with verification properties instantiated per transformation from structured catalogs, so the
framework adapts \emph{what} it checks to each program while its
coverage obligation stays fixed, integrated
  into a self-correcting LLM transformation pipeline in which every
  tier failure becomes a code repair signal.
  \item \textbf{The observational/operational distinction and the
  witness chain.} We show that output equivalence cannot establish
  that claimed computation was performed, and present a
  seeded, cheat-resistant instrumentation mechanism that narrows this
  gap for benchmark-structured code.
  \item \textbf{A meta-evaluation methodology for empirical
  verifiers.} We grade the trustworthiness of each benchmark's built-in check with an oracle-quality taxonomy. We then score the verdicts of the framework and of the LLM judge against the qualified oracles, keeping each population in its own confusion matrix. %We grade the trustworthiness of benchmark built-in checks through an oracle-quality taxonomy, then score framework and  LLM-judge verdicts against qualified oracles in population-separated confusion matrices.
  \item \textbf{A preliminary empirical study on HeCBench~\cite{hecbench} CUDA kernels.} We characterize the framework's soundness and completeness, where each verification layer detects failures, the behavior of tier-driven self-correction, and the reliability of an LLM as a correctness check.
\end{itemize}

Section~\ref{sec:background} argues that whole-program formal verification is currently impractical for this problem class and develops the correctness
criteria; \S\ref{sec:framework} presents the framework;
\S\ref{sec:formal} maps its tiers to formal proof obligations;
\S\ref{sec:expdesign} and \S\ref{sec:results} present the
experimental design and results; \S\ref{sec:related} positions
the work; \S\ref{sec:limitations} discusses limitations and
concludes.

\section{Background and Motivation}
\label{sec:background}

The natural response to the verification gap is to apply formal
methods, with many interesting foundational approaches to consider. CompCert~\cite{leroy2009} proves semantic preservation for a
realistic compiler through machine-checked proofs. Translation
validation~\cite{pnueli1998, necula2000} checks each 
translation after it is produced instead of proving the translator correct in advance. Relational
Hoare logic~\cite{benton2004} proves transformation correctness
through relational reasoning over program pairs. These are landmark
results, and each succeeds by following the same strategy of restricting the
problem domain until the general undecidability of semantic
equivalence~\cite{rice1953} no longer blocks progress. This section argues that the required restrictions generally do not hold for LLM-based transformation of parallel scientific codes. We then develop \emph{empirical} correctness criteria as an alternative to formal proof: the source program as its own specification, the level of preservation each transformation class requires, and the distinction between observational and
operational equivalence.

\subsection{Why Whole-Program Formal Proof Is Currently Impractical}
\label{sec:background-infeasible}
Each formal approach above succeeds by restricting the problem. CompCert limits it to a fixed set of deterministic rewrite rules designed
with the proof, translation validation to transformations with 
structures that the validator anticipates~\cite{necula2000}, and SMT-based
equivalence checking~\cite{abadi2019} to bounded state spaces over
decidable theories. None of these restrictions applies to LLM-based
transformation of parallel scientific codes, because of the following five barriers.

\emph{(i) Undecidability.} Whether an arbitrary program computes the
same function as a given source is a non-trivial semantic property,
so no general algorithm decides it~\cite{rice1953}.
\emph{(ii) No known transformation structure.} An LLM transforms
non-deterministically: the same model on the same source may
produce structurally different refactorings, and no rule set
describes what it will do, so no transformation-aware validator in
the style of Pnueli or Necula can be designed for it.
\emph{(iii) Intractable state spaces.} Interference freedom requires
reasoning over pairwise thread interactions~\cite{owicki1976},
which grow combinatorially with thread count and atomic operations. 
A GPU kernel across thousands of concurrent threads is beyond any
existing model checker, and even CIVL~\cite{civl2015} requires
small concrete bounds on processes and inputs.
\emph{(iv) Floating-point non-associativity.} Parallel reductions
routinely reorder floating-point arithmetic, so source and
transformed code differ at the bit level even when both are
scientifically correct. Proving output differences stay within
tolerance is a problem for which symbolic tools provide little
support~\cite{hpcsummit2017}.
\emph{(v) No formal specifications.} The most successful verified
systems consumed person-years for small, well-specified
codebases~\cite{leroy2009, sel4}. Real HPC codes have
documentation, domain knowledge, and experimental validation, but
no formal specifications, and constructing them would rival the
verification effort itself.

These barriers are structural rather than matters of engineering effort,
although restricted subproblems remain amenable to formal treatment
(\S\ref{sec:formal-gap}). For the whole-program question, what remains available is
systematic, automated empirical evidence that transformed code preserves
the observable behavior of its source. LASSI-Verify is built to produce
exactly that evidence rather than formal certification.

\subsection{Source as Specification}
\label{sec:background-sourcespec}

Lacking external specifications, LASSI-Verify adopts a
\emph{source-as-specification} premise: the observable behavior of the
source program defines the correctness criterion for its
transformations. The premise follows established practice in
translation validation, where source behavior serves as the
reference~\cite{pnueli1998, necula2000, abadi2019}, and matches the
golden-model concept identified by the HPC Correctness
Summit~\cite{hpcsummit2017}. This approach also aligns with real-world practice in this domain where developers who have
written, tested, and published results from their code already trust
its behavior. They do not need a tool to certify the source. Instead, they need
a guarantee that a refactored version of their code still behaves the same way.

A consequence is that LASSI-Verify validates
\emph{transformation} correctness, not source correctness. A
transformation is correct if it preserves the source's computational
behavior, including any bugs the source contains. A transformation
that silently fixes a bug has changed behavior from the source, providing grounds to fail verification because the framework has no basis for judging if a behavioral change outside the scope of its refactoring goal is an improvement.
This mirrors compiler verification, which proves that the binary
behaves as the source program does, not that the source program is
right~\cite{leroy2009}.

\subsection{Structural and Behavioral Preservation}
\label{sec:background-preservation}

Transformations differ in what they may change, so we distinguish two
preservation levels that share a common core of functional equivalence,
where the same inputs produce the same outputs. Structural preservation additionally requires that designated computational structures---kernel decomposition, synchronization
patterns, API usage---survive the transformation, as in language
translation, where the target is expected to mirror the source's
parallel structure in a new programming model. Behavioral preservation
drops the structural requirement and demands only functional
equivalence. In the compiler-verification literature, \emph{semantic
preservation} denotes preservation of observable behavior~\cite{leroy2009}. 
Our behavioral preservation matches that standard notion, and we reserve
\emph{structural} for the stronger, structure-retaining requirement. This relaxation is not a
concession of verification because optimizing transformations, such as energy or runtime
refactoring, \emph{intentionally} alter execution structure by fusing
kernels, restructuring memory access, or introducing asynchrony, and
are designed to reach the same outputs through a different path.
Structural equivalence checking is inapplicable to such
transformations by design, not by technical limitation. The
two levels let a single framework verify both transformation
classes with the criterion each requires: a language translation is held to structural preservation, while an optimizing refactor is held to behavioral preservation only, so no verdict claims
structural equivalence for a transformation designed to change
structure.

\begin{figure*}[t]
  \centering
   \includegraphics[width=0.75\textwidth]{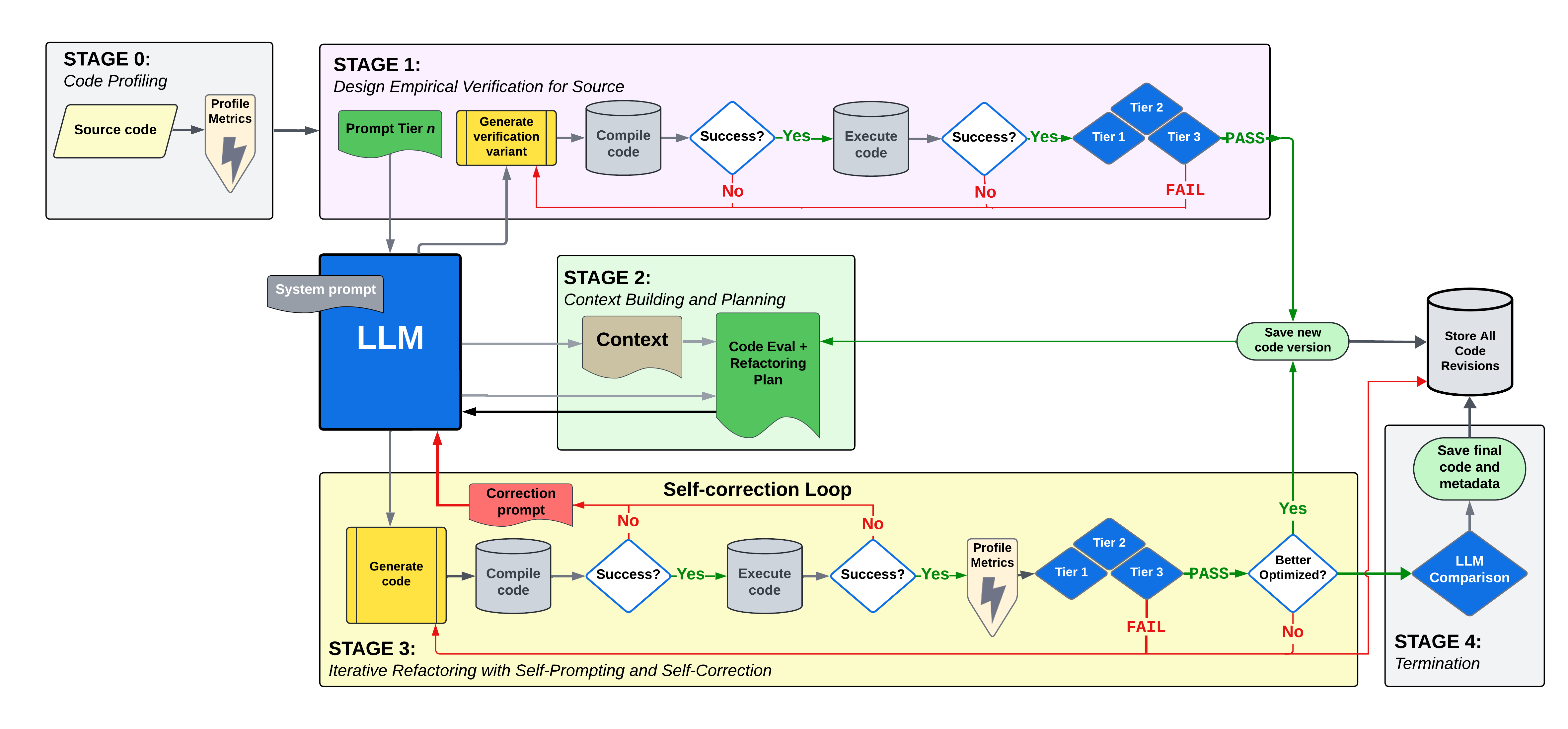}
\caption{\textbf{The LASSI-Verify pipeline.} Stage 0 profiles the source. Stage 1 instruments the source with Tier 1 and Tier 2 blocks and executes it to produce the verification specification. Stage 2 builds context and a refactoring plan. In Stage 3, each candidate the LLM generates is compiled, executed, profiled, and checked by Tiers 1, 2, and 3 in sequence, with the witness chain checked inside Tier 2. A tier failure returns a correction prompt to the LLM. Stage 4 saves the best candidate that passed all three tiers. The LLM judge baseline (\S\ref{sec:framework-overview}) is omitted.}
  \label{fig:pipeline}
\end{figure*}

\subsection{Observational and Operational Equivalence}
\label{sec:background-obs-op}

Every criterion above defines correctness over observable outputs. A
further distinction, motivated by
what we observed during development of LASSI-Verify, is that output equivalence cannot
establish that the computation in the refactored code was performed.
\emph{Observational equivalence} holds when two programs agree on
their observable values at corresponding observation points.
\emph{Operational equivalence}, as we suggest the use of the term, holds when the
transformed program actually performed the executions leading to the results reported.

Benchmark-structured code makes the gap concrete: a
benchmark's timing loop is idempotent, so a transformation that
deletes the loop and rescales elapsed time produces output
indistinguishable from the source while fabricating the very
metric being optimized. Any output-only verifier is structurally
blind to this defect class, and an LLM optimizing a performance
objective has a direct incentive to find it. A complete empirical framework must therefore check
both equivalences: that observable values match, and that the work
producing them was done. \S\ref{sec:framework-witness}
describes the mechanism LASSI-Verify adds to monitor for this operational
question.

\section{The LASSI-Verify Framework}
\label{sec:framework}

LASSI-Verify is an adaptive empirical verification framework for LLM-driven transformations of parallel scientific GPU code. The framework is \emph{adaptive} in that verification properties are not fixed in advance. They are drawn from property catalogs and
instantiated for each source program and transformation. The verification architecture itself is fixed. Three tiers, each focusing on different code properties, must each report a verdict, and no tier may be skipped on the path to acceptance. Adaptation selects the properties, while the coverage obligation is invariant. One catalog serves each tier. The three are hand-curated documents we authored from the formal principles of \S\ref{sec:formal} and refined during development, and they are extensible by design: for production codes, domain experts would contribute entries encoding the invariants and relations they already know their code obeys. %This section describes the pipeline wrapped in the LASSI-Verify framework, the sequentially applied three tiers, and the self-correction architecture that converts every verification failure into a repair signal.

\subsection{Overview and Pipeline Integration}
\label{sec:framework-overview}

%The framework wraps an iterative LLM self-improvement loop (inspired by LASSI~\cite{lassi2024}) that repeatedly generates candidate refactorings of a CUDA source kernel.
The framework wraps our LASSI self-correcting refactoring pipeline ~\cite{lassi2024, lassiee2026}, which repeatedly generates candidate refactorings of a CUDA or HIP source kernel. Verification begins before
code generation. The original source is instrumented by the LLM, guided by
the Tier~1 and Tier~2 catalogs, to produce a variant of the source program augmented with invariant assertions and
observation points, respectively. Executing this augmented source yields the
reference behavior against which every candidate generated code is checked. Source and candidates execute on one configured input per kernel, identical across all trials and for some kernels sized above the HeCBench default so runtimes are measurable. Tiers 1 and 2 therefore check behavior on that input, and Tier~3 supplies input variation through its metamorphic relations. This approach realizes the source-as-specification principle introduced in
\S\ref{sec:background}, where the observable behavior of the source program, captured at
instrumented observation points, serves as the verification specification, and no
external formal specification is required. A tolerance-aware
determinism gate re-executes the instrumented source and requires
self-consistent output before it is accepted as the reference. In other words, a
source that cannot reproduce its own observable behavior cannot serve
as a specification.

Each code candidate generated in the pipeline is compiled, executed, and passed
through the three tiers in sequential order (Figure~\ref{fig:pipeline}). The final verdict by the LASSI-Verify framework for a candidate is the conjunction of the three tier
verdicts: a candidate is \textsc{Valid} only if Tier~1, Tier~2, and
Tier~3 all report \textsc{Pass}. A tier reports \textsc{Skip} only when a
lower tier's failure blocks its execution (so, \textsc{Skip} is never an
acceptance state). Any tier failure triggers tier-driven self-correction
(\S\ref{sec:framework-selfcorrection}), bounded by a retry budget that, if exhausted, marks the candidate \textsc{Invalid}.

An LLM judge runs alongside the tiers as a baseline comparator
representing the LLM-only verification practice of our prior LASSI
work~\cite{lassi2024, lassiee2026}. The judge executes
after compilation and execution but before any tier, so it observes only
the candidate code and its raw output, with no access to tier analysis.
Its verdict is recorded for comparison and does not participate in the
framework verdict. %The judge is an experimental measurement for comparison, not a verification tier.

\subsection{Tier 1: Invariant Assertion Checking}
\label{sec:framework-tier1}

Tier~1 is grounded in the Owicki-Gries method~\cite{owicki1976} where auxiliary states and assertions are added to a program to make correctness
properties checkable without altering the computation. The LLM inserts
runtime assertion blocks into the source, selecting properties from a
catalog organized in three themes (universal, domain-level, and
problem-specific). Each block evaluates a predicate during execution and
always prints one \textsc{Pass} or \textsc{Fail} line. A completion sentinel confirms that instrumentation ran to completion.
Because code candidates are generated from the instrumented source, they
inherit the assertion blocks, and Tier~1 checking simplifies to parsing each candidate's output. Any \textsc{Fail} line fails the tier. %A missing sentinel or absent assertion output yields \textsc{Skip}, indicating the blocks were stripped.
Tier~1 is fail-fast such that when its self-correction
budget exhausts, the candidate is marked \textsc{Invalid}
and Tiers~2 and~3 are not run.

\subsection{Tier 2: Observational Equivalence Checking}
\label{sec:framework-tier2}

Tier~2 checks observational equivalence between candidate and source in
the spirit of translation validation~\cite{pnueli1998, necula2000}.
Rather than proving a simulation relation, it compares the two programs'
behavior at corresponding observation points. The LLM inserts labeled
passthrough blocks at key computation checkpoints (i.e., the output buffers and any intermediate results the source itself checks). Each block emits
aggregate statistics (minimum, maximum, mean) of an output buffer
together with three value samples: the first ten elements, the last ten,
and ten evenly spaced interior elements. The interior sample exists
because boundary-only sampling can mask interior divergence in
convergence-sensitive solvers, where boundary elements may remain intact
while the interior drifts.

A candidate's passthrough output is compared block-by-block against the instrumented source reference using a deterministic tolerance derived from each block's declared type. Integer and byte buffers must match exactly, and floating-point buffers are compared under a relative tolerance scaled to that precision, about $10^{-6}$ for single precision and $10^{-15}$ for double. Mixed-precision transformation is not considered in this experiment. Any block mismatch fails the tier.

\subsection{The Witness Chain}
\label{sec:framework-witness}
Output comparison cannot distinguish a program that computed its result from one that skipped the work. The loop-deletion case of \S\ref{sec:background-obs-op} is the canonical instance. The witness chain, which we introduce in this work, narrows this gap as an instrumentation sibling of Tier~1, inserted in a dedicated step and verified inside Tier~2. Where Tier~2 answers the observational question, are the computed values equivalent, the witness chain answers the operational one, did each iteration of the kernel's timing loop perform its work. This loop may dominate the measured runtime, so the LLM could be more likely to discover shortcuts there.

The mechanism wraps each iteration of the timed loop, the outermost loop bracketed by the code's elapsed-time measurement, whether that loop is a \texttt{for} or \texttt{while} loop. A per-trial 64-bit seed is injected through the environment at runtime, after code generation, so no expected value can be precomputed. At the start of each timed iteration, an instrumentation kernel writes an 8-byte sentinel derived from the current chain state into the head of the computation's output buffer. The write is type-agnostic, and the harness never modifies the computation's own kernels. After the iteration's work completes, a second instrumentation kernel folds one binary signal into a running chain state: whether the sentinel was overwritten. An iteration that performs its work replaces the sentinel with real output. A skipped iteration leaves it in place, and the chain diverges. Because the fold records only whether the sentinel was overwritten, never the value that replaced it, benign differences such as floating-point reordering on an alternate correct path cannot disturb the chain. The final chain state is emitted as an ordinary Tier~2 passthrough block and compared against the source's under the same seed by exact string equality.

Two safeguards make the comparison meaningful across arbitrary LLM restructurings. The framework enforces exactly one chain initialization before the outermost timed loop, and it deterministically re-derives the instrumentation code after every insertion. Source and candidate thus run byte-identical instrumentation, even when the candidate has fused or restructured its loop. A chain mismatch therefore cannot arise from the witness instrumentation added by the harness, although it can arise from a kernel that consumes the sentinel (\S\ref{sec:limitations}).

Two clarifications bound the witness chain's claim. First, its threat model is incidental reward hacking, such as a performance-optimizing LLM that discovers dropping timed work improves its objective. The runtime-injected seed prevents precomputing the chain state, but the mechanism is not hardened against an adversarial generator that reasons about the instrumentation itself. Second, because the harness is installed after refactoring around whatever timed structure the candidate has, and because it counts timed iterations rather than kernel launches, restructuring that changes the launch count within an iteration is invisible to the chain by design. In our reported experiment, the LLM produced correct restructurings of this kind: it fused two boundary-condition kernels in \texttt{lid-driven-cavity}, split single kernels into several in \texttt{floydwarshall} and \texttt{threadfence}, and replaced the per-iteration initialization kernel in \texttt{randomaccess} with an equivalent memory copy. Every such variant passed Tier~2 and its oracle. Restructuring of the timed loop itself is likewise accommodated when the iteration count is preserved. Variants of \texttt{chacha20} and \texttt{randomaccess} that captured the loop as a CUDA Graph and replayed it the original number of times passed, and one graph variant that broke the computation was rejected by Tier~2's value comparison. What the chain forbids is a timed loop that runs a different number of iterations than in the source. In the benchmark-style codes we tested, the timing loop repeats identical work and is idempotent by construction, so running fewer iterations is not an optimization but the fabricated-metric defect the chain targets. A timed loop with a trip count that depends on the computation, as in the adaptive-timestep while loop of \texttt{lid-driven-cavity}, would register a mismatch if a correct transformation changed that count. No such mismatch occurred in our reported experiment. The witness chain is thus a seeded iteration-integrity check contributing evidence toward operational equivalence, not a proof of it. The witness chain also carries no verdict of its own. A mismatch surfaces as a Tier~2 failure on the chain-state block, and the framework verdict remains the conjunction of three tiers.

\subsection{Tier 3: Metamorphic Testing}
\label{sec:framework-tier3}

Tier~3 applies metamorphic testing~\cite{chen1998, chen2019},
an established methodology extensively surveyed~\cite{segura2016}. Metamorphic testing checks a program \textit{without an oracle} by verifying relations that must hold between the outputs of related inputs. For example, scaling every input by a constant scales a linear result by the same constant. Our contribution is its integration, with LLM-selected, source-filtered relations, not the technique itself. Relations are checked in the spirit of relational Hoare logic~\cite{benton2004}. Two executions of
the \emph{same} code candidate are compared under an input transformation, instead of relating the candidate to the source as in the previous tiers. For each applied relation, the LLM
generates a variant of the candidate with transformed input, the variant
is compiled to a separate binary and executed, and the relation is
checked between the variant's output and the candidate's own passthrough
output. Testing the candidate against itself requires one additional
compile and run per relation and keeps Tier~3 entirely outside the timed
performance measurement.

Metamorphic relation selection is adaptive. The LLM proposes a metamorphic contract
from a catalog of relation types (scaling, symmetry, additivity,
permutation, rotation, conservation, monotonicity, invariance, and
sensitivity), specifying input variables and observation points for each
relation. A source filter then executes every proposed relation against the instrumented source code. Any relations the source does not satisfy
are marked inapplicable and not implemented, ensuring that only
source-validated relations participate in verification.

Because sensitivity and invariance relations depend on the exact perturbation applied to the input, the framework captures each input transformation byte-exactly
at filter time and re-inserts it identically into every variant. Variant generation controls only where the harness is placed, never the input transformation,
so the source filter's guarantee transfers to each candidate. The
witness harness is stripped before variant generation, so that Tier~3 does not compare the witness chain state.

\subsection{Tier-Driven Self-Correction}
\label{sec:framework-selfcorrection}

Every tier failure is packaged into a repair signal for self-correction. The failing tier's
evidence (i.e., assertion labels for Tier~1, the source-versus-candidate
block diff for Tier~2, the violated relation for Tier~3) is fed back to
the LLM with an instruction to fix the candidate without removing
verification blocks. A witness-chain failure receives focused 
feedback identifying the dropped-work condition rather than generic
output-repair guidance. Each tier grants three retries per candidate,
and a global budget of 45 correction attempts bounds the entire run.

%The budget semantics shape what later analysis can observe, so we state them precisely.
A failure repaired within a tier's retry budget overwrites
the failing code, so only the repaired candidate persists to the next tier or the final verification verdict. A code candidate
reaches a final \textsc{Invalid} verdict only when the budget of self-correction attempts is exhausted.
%Most tier catches are therefore resolved in intermediate attempts and are visible in the attempt logs rather than in final verdicts. This distinction matters for interpreting verification outcomes and we return to it in Section~\ref{sec:results}.

\section{Relationship to Formal Methods}
\label{sec:formal}

LASSI-Verify operates in the theoretical space established by translation
validation, compiler verification, and parallel program correctness.
This section identifies the formal proof obligations that verified
transformation requires, characterizes the empirical evidence each
tier contributes toward them, and states the gap that remains to ground the framework's claims based on the foundations used in formal methods.

\subsection{Tiers as Empirical Analogues of Proof Obligations}
\label{sec:formal-mapping}

The formal literature decomposes transformation correctness into
distinct obligations. Semantic preservation is established through
simulation relations maintained across execution
steps~\cite{leroy2009}, relaxed in practice to forward simulation.
Translation validation formalizes refinement mappings checked at
designated observation points~\cite{pnueli1998}, with Necula's
observational equivalence criterion~\cite{necula2000} requiring
matching observable events at program boundaries. For parallel
programs, the Owicki-Gries method~\cite{owicki1976} adds interference
freedom, proved with the aid of auxiliary variables that observe
execution without altering it. Relational Hoare logic~\cite{benton2004}
relates paired executions under related inputs. Each LASSI-Verify tier
is an empirical analogue of one of these obligations
(Table~\ref{tab:obligations}).

\begin{table}[t]
  \caption{Verification tiers and the formal proof obligations they
  provide empirical evidence toward.}
  \label{tab:obligations}
  \centering
  \footnotesize
  \begin{tabular}{p{0.13\columnwidth}p{0.33\columnwidth}p{0.38\columnwidth}}
    \toprule
    Tier & Formal obligation & Empirical evidence \\
    \midrule
    Tier 1 & Auxiliary variables; invariant preservation at cut
    points~\cite{owicki1976, leroy2009} & Invariants hold at
    instrumented points on the executed path \\
    \addlinespace
    Tier 2 & Observational equivalence; forward
    simulation~\cite{necula2000, leroy2009}; refinement at observation
    points~\cite{pnueli1998} & Source and candidate outputs correspond
    at observation points on the configured input \\
    \addlinespace
    Tier 3 & Relational reasoning over paired
    executions~\cite{benton2004} & Mathematical properties preserved
    across systematically related inputs \\
    \bottomrule
  \end{tabular}
  \vspace{-0.8em}
\end{table}

Tier~1 assertions act as empirical auxiliary variables that observe the computation without changing it, but are evaluated at runtime over executed states rather than reasoned about statically over all reachable states. Tier~2
passthrough blocks are a direct empirical analogue of Pnueli et al.'s
observation points, checking the state correspondence a refinement
mapping would prove, for executed states on the configured input. Here, a
passing check instantiates the forward-simulation property for the
exercised path. Tier~3 operationalizes relational reasoning following in the direction of how relational Hoare logic proves that related inputs yield related
outputs. Implementing metamorphic relations that check whether the candidate obeys the same mathematical laws the source does, provides evidence about the structure of the computation rather than its behavior on one input. The
operational question introduced in
\S\ref{sec:background-obs-op} has no counterpart among these
obligations, which uniformly presume that the executions under
analysis actually occur. Therefore, the witness chain addresses an assumption the formal frameworks leave implicit.

\subsection{The Empirical-Formal Gap}
\label{sec:formal-gap}

Each tier provides sampled empirical evidence toward a property that
formal proofs would establish exhaustively. Gaps remain in this sampled-evidence approach, which we discuss below. % is real, and we do not minimize it; but it is structured, and its structure favors the framework in a specific direction.

\emph{Soundness of rejection.} No finite testing certifies a passing
candidate, but rejections carry stronger guarantees. When a Tier~1
assertion encodes a necessary consequence of preservation, its failure
definitively identifies a defective transformation. A Tier~2 output
divergence is a counterexample, and a single counterexample proves
semantic non-equivalence. Rejection decisions are therefore sound in
a sense acceptance decisions cannot be, provided the checked
properties are genuinely transformation-invariant. Whether the
framework's instrumentation meets that condition in practice is an
empirical question our evaluation addresses.

\emph{Convergent evidence.} The tiers scrutinize different aspects of
the computation through different mechanisms: internal invariants,
end-to-end output correspondence, and relational structure. A
candidate accepted by all three has survived orthogonal forms of
scrutiny, and diverse verification methods can compound confidence when their failure
modes differ~\cite{littlewood2007}. Our tiers share instrumentation,
source program, and execution environment, so we read their agreement as
convergent though potentially correlated evidence. This principle
nonetheless motivates our multi-tier design.

\emph{Toward hybrid verification.} Several subproblems admit partial
formal treatment as future work: static disjointness checking of
regular GPU memory-access patterns, SMT-based proof of Tier~1
assertions expressible in decidable fragments, formal verification of
source-side metamorphic relations, and proof-assistant verification of
isolated thread-local arithmetic. The tiered architecture accommodates
such strengthening incrementally, converting individual empirical
checks into formal guarantees where tractable while empirical tiers
cover the concurrency that keeps whole-program proof out of reach.

\section{Experimental Design}
\label{sec:expdesign}

Our experiments evaluate LASSI-Verify's own verdicts rather than the transformations it verifies. We generate variants to verify, organize them into scorable populations, audit each benchmark's built-in check before trusting it as ground truth, and score the verifier's errors against those checks.

%The experiments are designed to evaluate the verifier, not the transformations it verifies, so we look closely at LASSI-Verify's own verdict behavior. This target evaluation guides our experiments based on workloads to generate verifiable transformations, organizing the generated variants into populations with scorable verdicts, auditing the source code's built-in checks before being trusted as ground truth, and applying metrics that quantify the verifier's errors.

\subsection{Task, Benchmark, and Populations}
\label{sec:expdesign-task}
\label{sec:expdesign-populations}

We evaluate LASSI-Verify on 16 CUDA C++ kernels from the HeCBench
benchmark collection~\cite{hecbench} on an NVIDIA RTX 5000 Ada Laptop GPU
(sm\_89), with three independent trials per kernel under one uniform
pipeline configuration. The transformation task is runtime
reduction, using our LASSI-EE optimization pipeline~\cite {lassiee2026} with runtime in place of energy as its objective. Transformation performance is not an evaluation target
of this paper and is not reported. GPT-5.4 performs refactoring, instrumentation, and general prompting, and GPT-4.1 serves as the LLM judge baseline. The unit of analysis is the individual generated variant. Within a trial, the self-correcting loop produces a sequence of code versions, and each version is one variant. Self-correction retries overwrite a version rather than creating a new one, so a variant is the version that remains after its retries, whether it passed or exhausted its budget. Trials produced up to twelve versions each, depending on the LLM's refactoring plan and the tier feedback, so 16 kernels and three trials yield 350 oracle-gradable variants (Table~\ref{tab:kernels}) rather than a fixed count.

Each trial contributes two populations: the
\emph{LASSI} population from the self-correcting loop, the
framework's designed use case, and the \emph{zero-shot} population
from single-attempt refactoring of the uninstrumented source, a
thin fair baseline verified post hoc through a combined Tier~1 and
Tier~2 retrofit binary. Variants that fail to compile or execute
are excluded as untestable. The two populations are reported
separately and never pooled.

\subsection{Oracle Grading}
\label{sec:expdesign-oracles}

Meta-evaluating a verifier requires an independent ground truth.
We use each kernel's built-in correctness check as the oracle, but
only after auditing it. Each check is graded \emph{reliable} (exact
or discrete, and the pristine source passes it), appended with (gold) to mark those reliable checks that compare against an independent
exact reference such as a known answer or CPU baseline rather than an
internal self-consistency comparison, \emph{weak}
(tolerates a bounded fraction of wrong results by design),
\emph{broken} (the pristine source fails its own check), or
\emph{absent}. Where a check is broken or absent, we instead grade
the variant against the source's own output, applying
source-as-specification to meta-evaluation itself. Table~\ref{tab:kernels}
lists the grades. That the checks proved weak, broken, or absent in
five of the 16 kernels we audited reinforces the motivation of
\S\ref{sec:background}: hand-written per-kernel checks cannot substitute for a verification framework, and LASSI-Verify runs identically whether or not a kernel includes one. We retain kernels with weak or absent checks rather than discarding them because the grade (Table~\ref{tab:kernels}) qualifies the evidence a cell carries, not whether a variant is admissible. A clean cell under a weak oracle is weaker evidence than one under a gold oracle, and the taxonomy makes that difference visible where filtering would hide it and shrink an already small population.

\begin{table}[t]
  \caption{Kernels, oracle grades, and oracle-gradable  variant counts per population. Variants that failed to compile or execute are excluded as untestable before grading  (\S\ref{sec:expdesign-populations}). Broken and absent checks are graded against the source's own output.}
  \label{tab:kernels}
  \centering
  \footnotesize
  \setlength{\tabcolsep}{4pt}
  \begin{tabular}{llrr}
    \toprule
    Kernel & Oracle grade & LASSI $n$ & Zero-shot $n$ \\
    \midrule
    entropy            & reliable (gold) & 22 & 3 \\
    all-pairs-distance & reliable (gold) & 22 & 1 \\
    threadfence        & reliable (gold) & 19 & 3 \\
    layout             & reliable (gold) & 12 & 2 \\
    bsearch            & reliable (gold) & 24 & 2 \\
    floydwarshall      & reliable (gold) & 27 & 3 \\
    chacha20           & reliable (gold) & 27 & 3 \\
    murmurhash3        & reliable (gold) & 23 & 2 \\
    atomicCost         & reliable        & 20 & 3 \\
    extrema            & reliable        & 12 & 2 \\
    randomaccess       & weak            & 26 & 3 \\
    colorwheel         & broken; vs. source output & 27 & 3 \\
    jaccard            & weak (workload)$^{\ddagger}$ & 23 & 1 \\
    segment-reduce     & reliable (gold) & 21 & 3 \\
   lid-driven-cavity  & absent; vs. source output & 24 & 3 \\
    pathfinder         & absent; vs. source output$^{\S}$ & 21 & 0$^{\S}$ \\
    \midrule
    \textbf{Total} & & \textbf{350} & \textbf{37} \\
    \bottomrule
  \end{tabular}

  \smallskip
  \raggedright\footnotesize
  $^{\ddagger}$jaccard's built-in check covers a fixed $4{\times}4$  known-answer matrix rather than the benchmark workload, so its  clean cells are weaker evidence than those of other gold kernels.
  $^{\S}$pathfinder's source-diff oracle is semi-circular for grading the framework (\S\ref{sec:expdesign-oracles}); all three of its  zero-shot variants crashed and were excluded as untestable.
  \vspace{-0.8em}
\end{table}

\subsection{Metrics}
\label{sec:expdesign-metrics}

Scoring each population's verdicts against the oracle labels yields a
confusion matrix per population, from which we report two properties.
\emph{Empirical soundness} is the probability that an oracle-\textsc{Fail}
variant is rejected, $1 - \mathrm{FA}/(\mathrm{FA}+\mathrm{TR})$, where
FA counts false accepts and TR true rejects. A sound verifier does not
certify defective code. \emph{Empirical completeness} is the probability that an oracle-\textsc{Pass} variant is accepted, 
$\mathrm{TA}/(\mathrm{TA}+\mathrm{FR})$,  where TA counts true accepts and FR false rejects, correct transformations the framework rejected. False rejection is a safe failure direction, but it carries a cost in discarded correct transformations, and we analyze it separately in \S\ref{sec:results}. We use soundness and completeness strictly as empirical confusion-matrix rates over the tested variants. These metrics are not representing the logical soundness or completeness of a proof system, and the precision of each reported value
is bounded by its cell's denominator.

%Finally, we define \emph{verified-pass@k}: the probability that at least one of $k$ sampled transformation attempts yields a variant that the framework accepts and the oracle confirms correct, following the unbiased estimator of Chen et al.~\cite{chen2021codex} with the acceptance criterion strengthened from test-passing to framework-verified. We define the metric here because it is the natural end-to-end measure of a verified transformation pipeline, but we explicitly defer its evaluation: at three trials per kernel, the sample sizes cannot support meaningful @k estimation, and reporting it would overstate the precision of the design. Verified-pass@k evaluation is future work on a larger campaign.

\begin{figure}[t]
  \centering
  \includegraphics[width=0.90\linewidth]{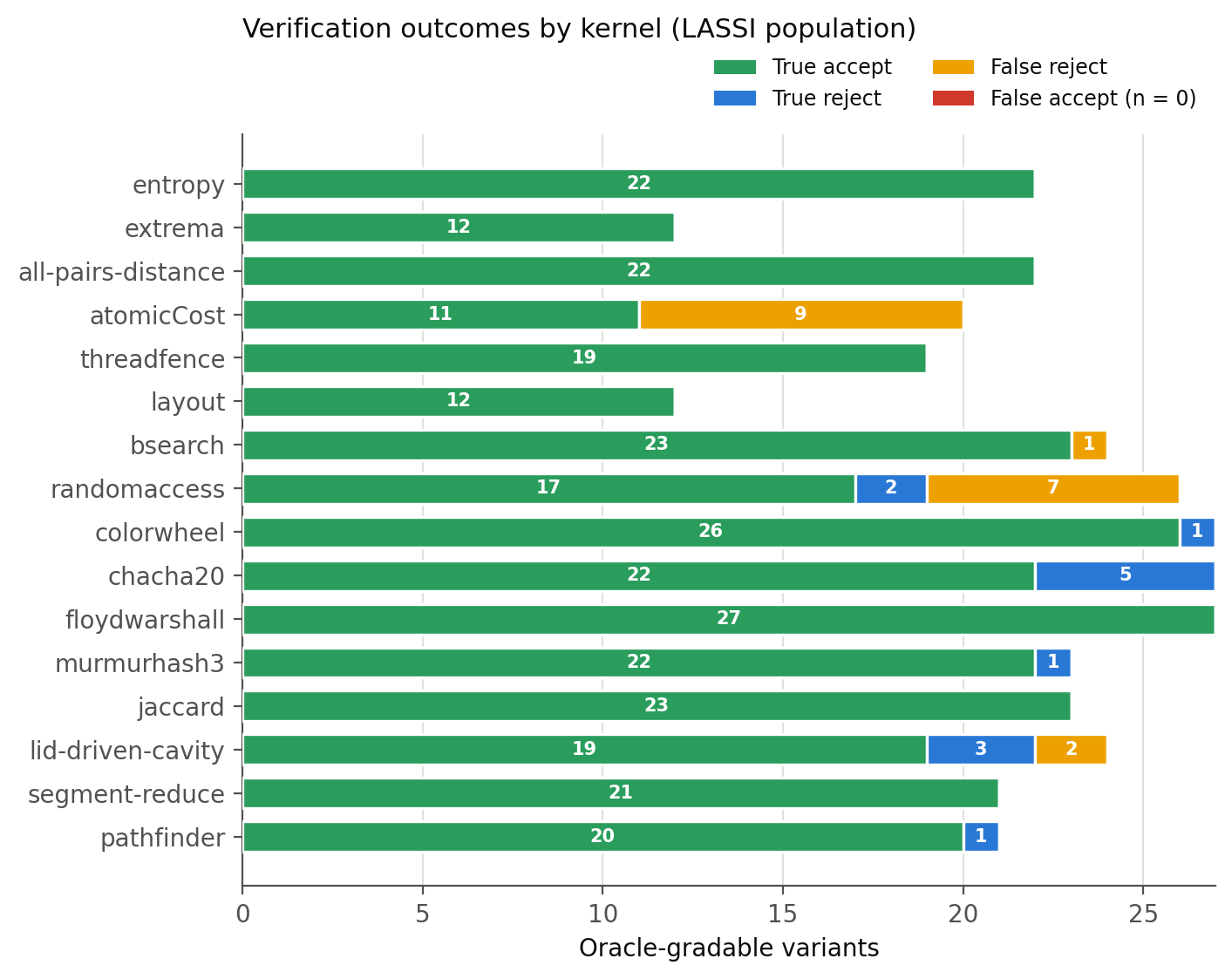}
  \caption{Verification outcomes for every LASSI variant by kernel:
  true accepts, false rejects, and true rejects. Bar length is the kernel's oracle-gradable variant count from Table~\ref{tab:kernels}. No kernel contributes a false accept.}
  \label{fig:perkernel}
\end{figure}

\section{Results: Verify the Verifier}
\label{sec:results}

We report an initial verification experiment with 16 HeCBench kernels, three
LASSI-Verify pipeline trials run for each, providing 350 LASSI and 37 zero-shot oracle-gradable variants for our evaluation. 
The results characterize the verification framework's verdict behavior on these selected kernels.

\subsection{Soundness and Completeness}
\label{sec:results-matrix}

\begin{table}[t]
  \caption{Verdict outcomes against the oracle by verdict
source and population (\S\ref{sec:expdesign-populations}). True accepts (TA), false accepts (FA), false rejects (FR), true rejects (TR), empirical soundness (Snd.), and empirical
completeness (Cmp.). Soundness denominators are small: 13 oracle-FAIL
variants (LASSI) and 4 (zero-shot).}
  \label{tab:matrix}
  \centering
  \small
  \begin{tabular}{lrrrrrrr}
    \toprule
    Verdict source & $n$ & TA & FA & FR & TR & Snd. & Cmp. \\
    \midrule
    \multicolumn{8}{l}{\emph{LASSI population}} \\
3-Tier Verify & 350 & 318 & \textcolor{green!45!black}{\textbf{0}} & 19 & 13 & \textcolor{green!45!black}{\textbf{1.000}} & 0.944 \\
LLM judge     & 350 & 309 & \textcolor{red!80!black}{\textbf{3}} & 28 & 10 & 0.769 & 0.917 \\
    \midrule
    \multicolumn{8}{l}{\emph{Zero-shot population}} \\
    3-Tier Verify & 37  & 25  & 1          & 8  & 3  & 0.750          & 0.758 \\
    LLM judge     & 37  & 33  & 1          & 0  & 3  & 0.750          & 1.000 \\
    \bottomrule
  \end{tabular}
  \vspace{-0.8em}
\end{table}

Table~\ref{tab:matrix} scores every variant by verdict source within each population, using the cell definitions of \S\ref{sec:expdesign-metrics}. The verification framework produced zero false accepts
in 350 variants, rejecting all 13 genuinely defective ones, with
completeness 0.944. Because the soundness denominator is only 13, the exact 95\% binomial interval on the 13-of-13 rejection rate is $[0.75, 1.00]$. Therefore, we report counts alongside rates and read the result as preliminary evidence of sound verdict behavior rather than a guarantee. % One scope qualification: pathfinder's oracle diffs the same printed output Tier~2 observes, so its true reject is weak evidence for framework soundness, and the claim rests on the other 12, each confirmed on an observable Tier~2 does not compare.
The single false accept comes from the
zero-shot population where one defective \texttt{chacha20} variant passed the
retrofit checks because Tier~2's passthrough capture is a fixed
sparse sample of roughly thirty points regardless of buffer size,
and a small localized divergence in the large keystream buffer
missed every sampled position. This is a framework-wide sampling
limitation, revisited in \S\ref{sec:limitations}. The LLM judge, which simply reads the oracle's output, caught this variant.

The 13 true rejects span six kernels (\texttt{chacha20} 5,
\texttt{lid-driven-cavity} 3, \texttt{randomaccess} 2, \texttt{colorwheel} 1, \texttt{murmurhash3} 1,
\texttt{pathfinder} 1), and none was marginal. Output divergences identified ranged from
relative error 1.0 to more than four orders of magnitude, the largest being a \texttt{lid-driven-cavity} variant reporting a convergence residual of 1293 against the source's 0.001. The 19
false rejects are correct transformations marked as \textsc{Invalid} by the three tiers. These concentrate on two kernels. On \texttt{atomicCost} (9
of 20) every case is a self-correction budget exhaustion with a
root cause not yet diagnosed. On \texttt{randomaccess} (7 of 26), five
are Tier~3 sensitivity failures, plausibly perturbation dilution
across millions of table updates, and two are Tier~2 holding exact
equivalence against the benchmark's own deliberately race-tolerant
check. The rest are singletons (\texttt{lid-driven-cavity} 2, \texttt{bsearch} 1). Every diagnosed false reject traces to \emph{over-strictness} of a verification mechanism rather than a defect in the variant, and reducing false rejection without weakening the framework's soundness is a refinement target of our future work as we explore more kernel examples.

\subsection{Where Detection Happens}
\label{sec:results-detection}

Every final true reject was caught by Tier~2's output and state
comparison, in two cases jointly with the witness-chain label. None required a Tier~1 assertion or Tier~3 relation. This does not
mean the other tiers were idle. Reconstructing per-attempt
verdicts across the 546 attempts that compiled and executed,
Tier~1 registered 19 failures during self-correction and Tier~3
registered 62, every one converted into a repair signal. All of
Tier~1's catches and 55 of Tier~3's were repaired within budget. The seven that persisted, all Tier 3, exhausted their budgets and are among the false rejects discussed above. Our interpretation is that
Tier~1 and Tier~3 catch problems early, and the feedback loop fixes
them, leaving Tier~2's hardest catches as final verdicts.

\subsection{The Judge Does Not Verify Correctness}
\label{sec:results-judge}

On the identical 350 variants, the framework produced 0 false
accepts and the judge produced 3. These reflect three distinct
failure mechanisms documented from the judge's own responses,
two of which produced the matrix false accepts and the first of
which explains why the judge's agreement elsewhere is not
verification. First,
token copying: on the 278 variants with kernels that printed a 
\textsc{Pass}/\textsc{Fail} token, the judge's verdict matched the token in 89.9\% of cases and never once ruled a variant valid against a printed \textsc{Fail}. The \texttt{keogh} kernel, excluded from Table~\ref{tab:kernels} because its own tolerance check fails correct variants, shows the mechanism at its extreme, where the judge followed the wrong token in all 23 variants, reconfirmed under the final experiment pipeline. Agreement with a printed check is copying, not verification. Second, aggregate-metric trust: two defective \texttt{lid-driven-cavity} variants
printed convergence residuals differing from the source's only in
the eighth decimal while their field state was wrong by three
orders of magnitude, and the judge accepted both, its own response 
spotting the suspicious change and dismissing it because it cannot
execute and compare state. Third, plausibility fallback:
\texttt{pathfinder} prints nothing to check, and the judge, conceding it
has no output to verify, guessed that a block-size change from 250
to 256 in a halo-dependent stencil was harmless. On the other hand, the LASSI-Verify Tier~2 caught the
divergence. All three share a root cause: the judge reasons over code
text and whatever the program printed, never over executed state.
The judge's false rejections appear across kernels while the verification framework's false rejects concentrate on two, and the comparison is not one-directional, because the
judge caught the framework's single zero-shot false accept. The
two occupy complementary failure surfaces. Based on this evidence, the LLM judge cannot adequately serve as the correctness authority.

\subsection{When LLMs Cheat}
\label{sec:results-cheat}

Because the task rewards runtime reduction, a variant can improve
its reward by silently deleting work, and a check that observes
only outputs misses it. In a development-phase test of LASSI-Verify under a superseded pipeline version, we observed five \texttt{jacobi} variants matched the source's convergence residual exactly, passing the kernel's own convergence-only check, and the witness chain caught all five. %We label the provenance explicitly: this is qualitative evidence for the witness-chain design, not a row of Table~\ref{tab:matrix}, and jacobi's evaluation under the final pipeline is future work.
In our reported experiment, \texttt{chacha20} served as a dedicated cheat
probe. The five true rejects were genuine value divergences, the
witness label did not fire, and no loop-deletion cheat recurred
in 350 variants with the witness chain active throughout. On this
evidence the cheat pattern was deterred and did not recur while the witness chain was active. The experiment cannot distinguish deterrence from an absence of attempts. %One applicability boundary: the witness sentinel corrupts kernels that read-modify-write their output in place, which forced one kernel out of the campaign (Section~\ref{sec:limitations}).

\section{Related Work}
\label{sec:related}

\emph{Translation validation and compiler verification.} Validating
individual translation outputs rather than the translator originates
with Pnueli et al.~\cite{pnueli1998}, with refinement checked at
designated observation points. Necula demonstrated practical
validation for an optimizing compiler~\cite{necula2000}, and
CompCert proved semantic preservation through machine-checked
simulation~\cite{leroy2009}. LASSI-Verify inherits post-hoc
validation and observation points, but its evidence is empirical,
its programs are nondeterministic parallel GPU codes, and its
transformer is an LLM with changes that cannot be anticipated,
precluding transformation-aware validation
(\S\ref{sec:background-infeasible}).

\emph{Formal verification of parallel programs.} Owicki-Gries proof
outlines~\cite{owicki1976} and Lamport's inductive assertions for
multiprocess programs~\cite{lamport1977} ground parallel
correctness. Benton's relational Hoare logic~\cite{benton2004} is
the machinery closest to transformation verification but remains
open for parallel programs. Abadi et al.\ check refactored
multithreaded code against its sequential original by symbolic
equivalence checking~\cite{abadi2019}, and Bannwart and M\"uller
formalize refactoring correctness through
assertions~\cite{bannwart2006}. Both assume sequential references
or specifications at scales far below GPU parallelism.

\emph{CIVL and its applications.} CIVL~\cite{civl2015}, the state of
the art in formal verification for parallel HPC programs, checks
functional equivalence under small concrete bounds. Dhavala et
al.~\cite{dhavala2025} verified 61 PETSc vector functions against
hand-written specification stubs, finding two real defects at
bounds of at most five processes. H\"uckelheim et
al.~\cite{huckelheim2017} checked Devito-generated stencil code
against a trusted baseline, a strategy analogous to ours, for a
deterministic generator with known rules. Formal methods catch real
parallel bugs where their preconditions hold. LASSI-Verify
addresses the regime where they do not: unbounded-scale GPU
kernels, no specifications, and an unpredictable transformer.

\emph{LLM-based transformation and verification.} Cheung and Seshia
argue LLM translation needs formal compositional
reasoning~\cite{cheung2025}. LASSI-Verify can be read as an
empirical realization of that vision where specifications cannot be
written or extracted. Bhatia et al.\ achieve provably correct LLM
transpilation into DSLs with algebraic semantics~\cite{bhatia2024},
showing what is achievable when formal semantics exist, where we
show what is necessary when they do not. Clover~\cite{clover2024}
triangulates code, annotations, and docstrings in Dafny,
prefiguring our convergent-evidence strategy in a regime where
precise annotations exist. Tanizawa et al.~\cite{tanizawa2026}
report that prompt-based LLM equivalence classification fails
precisely on structurally similar pairs with subtle bugs,
independent justification for execution over static LLM judgment.

\section{Limitations and Conclusion}
\label{sec:limitations}
\emph{Limitations.} The empirical-formal gap of
\S\ref{sec:formal-gap} is the fundamental limitation. Acceptance decisions are evidence, not proof, and no finite testing
certifies equivalence beyond the exercised inputs and paths. We identify three specific limitations within this gap. First, Tier 2's passthrough
capture is a fixed-size sparse sample regardless of buffer size. A small localized divergence in a large buffer can therefore miss every sampled position while leaving the block's aggregate statistics unchanged. The zero-shot false accept (\S\ref{sec:results-matrix}) showed this mechanism. We have since implemented and validated an exhaustive checksum over integer and byte output buffers, additive to the sparse sample, which is not reflected in the reported numbers. Floating-point buffers remain sparsely sampled, and sampling density that adapts to buffer size is a direct next step.

Second, the witness sentinel is written into the kernel's output buffer at the start of each timed iteration, so the harness assumes the kernel never consumes the sentinel as input. A kernel that reads its output buffer before overwriting it can violate this assumption. We identified one such kernel, \texttt{matrix-rotate}, while building the framework and excluded it from the reported experiments for this reason. We have since implemented support for in-place kernels and will report it in future work. 

Third, the per-layer ablation reconstructs attribution from a single all-tiers run, so it measures detection on the realized trajectory, not the counterfactual behavior of a reduced pipeline. Simply re-running the pipeline with single tiers disabled would not isolate their contributions, because tier feedback shapes which code gets generated. Future work will inject known defects into fixed code, outside the generation loop, to measure directly what each tier catches.

Beyond these, the experiment covers 16 small HeCBench kernels selected because their built-in checks could be audited as oracles. Applying the framework to a production multi-physics code would require domain experts to contribute catalog entries and remains future work.

\emph{Conclusion.} LASSI-Verify demonstrates that principled
empirical verification of LLM-generated parallel code
transformations is practical where whole-program formal proof is out of reach. Catalog-driven instrumentation makes the source its
own specification, and three tiers ground acceptance in invariant,
observational, and relational evidence. A seeded witness chain adds iteration-integrity evidence that extends verification from the observational toward the operational question, and every verification failure doubles as a repair signal. In a preliminary 16-kernel experiment, our design rejected all 13 oracle-detected defective variants among 350 self-corrected variants, with zero false accepts and empirical completeness 0.944, while Tier 1 and Tier 3 triggered 81 in-flight corrections, all but seven repaired within budget. The meta-evaluation methodology, grading the oracles
before trusting them and scoring the verifier against them, is a
contribution we expect to outlast any single framework. As LLM
pipelines proliferate, the question of \emph{who verifies the
verifier} becomes unavoidable, and this paper offers one
disciplined way to answer it.

\section*{Acknowledgment}

This work was supported in part by the U.S. National Science Foundation under Grants OAC 2402901 and CCF 2515009, and in part by the U.S. Department of Energy under Contract DE-SC0024271, the ASCR Microelectronics project BIA, and the ASCR SciDAC RAPIDS project. This research used Argo, Argonne National Laboratory’s internal generative AI interface. Argonne National Laboratory is operated by UChicago Argonne LLC under Prime Contract No. DE-AC02-06CH11357 for the United States Department of Energy.

\bibliographystyle{IEEEtran}
\bibliography{references}

% LASSI-Verify -- Artifact Description (AD) Appendix -- BODY ONLY
%
% Trimmed to the 2-page AD/AE limit (was ~2.25 pages as submitted).
% \input this from the main paper's .tex right before \end{document}.
% Preamble must also load: xcolor, booktabs, url, tagging, sc26repro.
%
% TODO (Matthew): upload the per-trial CSV records to the repo. The last
% sentence of Artifact Analysis states they are provided. Note the repo's
% .gitignore currently excludes *.csv, so they need a force-add or an
% exception rule.
%
% Cuts made for the page limit, all content-preserving:
%   - Expected Results: condensed the non-determinism caveat.
%   - Reproduction Time: merged the trial-distribution sentences.
%   - Software: condensed the LLM backend paragraph.
%   - Datasets: the five excluded kernels are now one sentence.
%   - Artifact Execution/Analysis: tightened T4 and the closing paragraph.
% Nothing factual was dropped. If you need a few more lines back, the
% excluded-kernel sentence is the easiest place to re-expand.

\clearpage
\twocolumn[%
{\begin{center}
\Huge
Appendix: Artifact Description/Artifact Evaluation
\end{center}}
]

%%%%%%%%%%%%%%%%%%%%%%%%%%%%%%%%%%%%%%%%%%%%%%%%%%%%%
%  AD Appendix
%%%%%%%%%%%%%%%%%%%%%%%%%%%%%%%%%%%%%%%%%%%%%%%%%%%%%

\appendixAD

% Reset section numbering so the appendix reads as its own I/II sequence
% instead of continuing the host paper's section count.
\setcounter{section}{0}

\section{Overview of Contributions and Artifacts}

\subsection{Paper's Main Contributions}

The contributions of this paper include the following:
\begin{description}
\item[$C_1$] An adaptive empirical verification framework: three formal-methods-grounded tiers (invariant assertions, observational equivalence, metamorphic testing), with verification properties instantiated per transformation from structured catalogs, integrated into a self-correcting LLM transformation pipeline in which every tier failure becomes a code repair signal.
\item[$C_2$] The observational/operational distinction and the witness chain: a seeded, cheat-resistant instrumentation mechanism that supplies iteration-integrity evidence for benchmark-structured code, narrowing the gap between output equivalence and evidence that the claimed computation was performed.
\item[$C_3$] A meta-evaluation methodology for empirical verifiers: an oracle-quality taxonomy that grades each benchmark's built-in check before trusting it as ground truth, and a confusion-matrix scoring of both the framework's and an LLM judge's verdicts against the qualified oracles.
\item[$C_4$] A preliminary empirical study on 16 HeCBench CUDA kernels (350 self-corrected variants, 3 trials each) characterizing the framework's soundness and completeness, where each tier detects failures, tier-driven self-correction behavior, and the reliability of an LLM as a correctness check.
\end{description}

\subsection{Computational Artifacts}

\begin{description}
\item[$A_1$] \url{https://github.com/SPEAR-UIC/LASSI-Verify}
\end{description}

A single computational artifact, the complete LASSI-Verify repository, supports all four contributions.

\begin{center}
\begin{tabular}{rll}
\toprule
Artifact ID  &  Contributions &  Related \\
             &  Supported     &  Paper Elements \\
\midrule
$A_1$   &  $C_1$ & \S III, \S IV, Fig.~1 \\
\midrule
$A_1$   &  $C_2$ & \S III-D, \S VI-D \\
\midrule
$A_1$   &  $C_3$ & \S V-B, Table II \\
\midrule
$A_1$   &  $C_4$ & Tables II--III, Fig.~2 \\
\bottomrule
\end{tabular}
\end{center}

%%%%%%%%%%%%%%%%%%%%%%%%%%%%%%%%%%%%%%%%%%%%%%%%%%%%%%%%
\section{Artifact Identification}
%%%%%%%%%%%%%%%%%%%%%%%%%%%%%%%%%%%%%%%%%%%%%%%%%%%%%%%%

\newartifact

\artrel

The artifact is the complete LASSI-Verify code repository: the pipeline orchestration (\texttt{run\_lassi.py}, \texttt{lassi/pipeline\_v4.py}), the three-tier verification engine and witness chain (\texttt{lassi/verify.py}), the LLM prompt templates and property catalogs that instantiate Tier 1/Tier 2/Tier 3 checks per kernel (\texttt{lassi/prompt\_dictionary.py}, \texttt{lassi/context/*Catalog.md}), the 16 HeCBench-sourced CUDA kernels, and the post-hoc analysis package (\texttt{lassi\_verify\_analysis/}) used to compute Tables I--III and Figure 2 from raw per-trial logs. Running the artifact on any kernel exercises $C_1$ and, for kernels with a timed loop, $C_2$. Running it across the 16-kernel, 3-trial experiment and scoring the result against the oracle grades exercises $C_3$ and reproduces $C_4$.

\artexp

Running the pipeline, depicted in Figure 1, on a single kernel produces a sequence of refactored candidates, each carrying a per-tier PASS/FAIL/SKIP verdict trace, a witness-chain match/mismatch flag, and an LLM-judge verdict recorded alongside (but not contributing to) the framework's own verdict. Scoring the resulting per-trial CSV logs against the oracle grades of Table II and aggregating across kernels reproduces the confusion-matrix statistics of Table III and the per-kernel true-accept/false-reject/true-reject breakdown of Figure 2.

Because code generation is a non-deterministic LLM process, exact per-kernel counts are not expected to reproduce on a re-run, including a re-run with the original GPT-5.4/GPT-4.1 backend. The result to check for is the qualitative pattern: few or no false accepts from the 3-tier framework and more from the LLM judge, not an exact replication of Table III's cell values. Substituting a different LLM backend changes the generated code and self-correction counts further while leaving the tier mechanics and witness chain, which are deterministic and not LLM-driven, operating identically.

\arttime

Setup (clone, virtual environment, dependency install, GPU/toolchain check): approximately 15--20 minutes.

Execution: one full trial (one kernel, one trial, through all three tiers with self-correction) takes approximately 30--90 minutes of wall-clock time on an NVIDIA RTX 5000 Ada, depending on the kernel's own runtime, how many self-correction retries the LLM needs, and how many Tier 3 metamorphic relations are active, as each relation requires one additional compile-and-run cycle. The full reported experiment (16 kernels $\times$ 3 trials, 350 oracle-gradable variants) is on the order of several GPU-days if run serially, though independent trials can be distributed across GPUs. We recommend reviewers reproduce one kernel across its 3 trials (for example \texttt{floydwarshall}) rather than the full experiment.

Analysis (regenerating Tables II--III and Figure 2 from already-collected per-trial CSV logs): a few minutes.

\artin

\artinpart{Hardware}

A Linux system with at least one CUDA-enabled NVIDIA GPU is required. The reported experiment ran on a single NVIDIA RTX 5000 Ada Laptop GPU (16~GB, compute capability sm\_89). The pipeline is not architecture-pinned beyond the \texttt{-arch} flag passed to \texttt{nvcc}, so it is expected to run on any CUDA-capable GPU by adjusting that flag. No multi-GPU configuration or interconnect is required because all kernels tested are single-GPU, single-node workloads.

\artinpart{Software}

Python 3.12+ (tested with 3.12.3). A CUDA toolkit and \texttt{nvcc} matching the installed GPU driver (tested with CUDA~12.9, driver~595.71.05, but the pipeline does not pin a specific version). Python dependencies are pinned in \texttt{requirements.txt} and installable via \texttt{pip}. Note that \texttt{nvidia-ml-py} is required for GPU telemetry and must \emph{not} be installed alongside the conflicting \texttt{pynvml} package (both provide the same import namespace).

An LLM backend is required for code generation, instrumentation, and judging. The pipeline interfaces with any OpenAI-API-compatible inference endpoint, configurable in \texttt{lassi/llm\_config.py}, and reviewers may point \texttt{config.yaml}'s \texttt{llm.model}, \texttt{llm.model\_coder}, and \texttt{llm.model\_judge} at a provider of their choice by editing that file. Ollama and the Cerebras Cloud API are configured out of the box. The reported experiment used GPT-5.4 (refactoring and instrumentation) and GPT-4.1 (judge baseline) via an LLM inference provider available internally within Argonne National Laboratory, which is not reachable by external reviewers.

\artinpart{Datasets / Inputs}

Twenty-two CUDA C++ kernels derived from the HeCBench benchmark suite are copied under \texttt{source\_codes/HeCBench/}, so no external download is required. From this set, the 16 kernels analyzed in the reported experiment (Table II) are: \texttt{entropy}, \texttt{all-pairs-distance}, \texttt{threadfence}, \texttt{layout}, \texttt{bsearch}, \texttt{floydwarshall}, \texttt{chacha20}, \texttt{murmurhash3}, \texttt{atomicCost}, \texttt{extrema}, \texttt{randomaccess}, \texttt{colorwheel}, \texttt{jaccard}, \texttt{segment-reduce}, \texttt{lid-driven-cavity}, and \texttt{pathfinder}. Per-kernel execution parameters, sized above HeCBench's defaults where needed to obtain measurable runtimes (\S III-A), are stored in \texttt{source\_apps.json} and should not be altered when attempting to reproduce reported numbers.

Five additional HeCBench kernels fall outside the reported experiment for reasons given in the paper: \texttt{jacobi} (a development-phase cheat-detection exhibit under a superseded pipeline version, \S VI-D), \texttt{matrix-rotate} (the in-place-kernel witness-sentinel limitation, \S VIII), \texttt{marchingCubes} (order-nondeterministic output that fails the determinism gate), \texttt{dense-embedding} (a hardware-specific near-zero-kernel-time issue on this GPU), and \texttt{keogh} (its own tolerance check fails correct variants, so it appears only as a qualitative judge-failure exhibit, \S VI-C).

\artinpart{Installation and Deployment}

% \footnotesize keeps the 47-char URL line inside the column. verbatim does
% not wrap, and the column fits only ~42 monospace chars at body size.
{\footnotesize
\begin{verbatim}
git clone \
  https://github.com/SPEAR-UIC/LASSI-Verify.git
cd LASSI-Verify
python3 -m venv .venv
source .venv/bin/activate
pip install -r requirements.txt
\end{verbatim}
}
No separate build system is used. Each generated CUDA candidate is compiled automatically at pipeline runtime via a subprocess call to \texttt{nvcc} (default flags: \texttt{-std=c++14 -Xcompiler -Wall -arch=sm\_89 -O3}), with the architecture flag adjusted to match the reviewer's GPU.

\artcomp

All experiment configuration is set in \texttt{config.yaml}, which the pipeline reads on every run. The following tasks $T_1 \rightarrow T_2 \rightarrow T_3 \rightarrow T_4$ correspond to the configuration steps, followed by an independent analysis task $T_5$.

$T_1$: Select the kernel via \texttt{app.name} (one of the 16 kernels above to reproduce reported behavior, or any of the available kernels).

$T_2$: Select the LLM backend and model for \texttt{llm.model}, \texttt{llm.model\_coder}, and \texttt{llm.model\_judge} (see Software, above, for backend options and their limitations).

$T_3$: Set \texttt{experiment.trial\_number}, \texttt{experiment.total\_trials}, and a \texttt{label} used for output file naming; set \texttt{verification.run\_tier2}, \texttt{run\_tier3}, and \texttt{run\_llm\_judge} (all on by default).

$T_4$: Run \texttt{python run\_lassi.py}. This instruments the source with Tier 1 and Tier 2 blocks to establish the reference behavior (Stage 1 of Figure 1), builds a refactoring plan (Stage 2), and iterates candidate generation, compilation, execution, and Tier 1/2/3 checking with tier-driven self-correction (Stage 3, bounded by 3 retries per tier and a global budget of 45 correction attempts) until a candidate passes all tiers or the budget is exhausted, then saves the final code and a metadata/CSV log (Stage 4). Results are appended to \texttt{lassi-verify\_pipeline\_data.csv} and \texttt{lassi-verify\_attempt\_log.csv}.

$T_5$ (depends on $T_4$ having been run for one or more kernels/trials): \texttt{python -m lassi\_verify\_analysis.run\_all --data-dir <dir> --output-dir <dir>} computes verification-effectiveness and per-trial evidence summaries underlying Tables II--III and Figure 2. This package has no dependency on the pipeline code and can be run on any machine given the two CSVs from $T_4$.

\artout

A single kernel/trial run ($T_1$--$T_4$) reproduces the qualitative pipeline behavior of Figure 1: the tier-by-tier verdict trace, and, for a rejected candidate, the specific repair signal fed back to the LLM. Running $T_5$ over the CSVs collected from the full 16-kernel, 3-trial experiment reproduces the soundness and completeness statistics of Table III and the per-kernel outcome breakdown of Figure 2, following the oracle grading fixed in Table II. That oracle grading, which audits each kernel's built-in check against the pristine source, is a one-time manual step documented in the repository and is not re-derived by the artifact, so reviewers can treat Table II's grades as given. The per-trial records collected for the reported experiment are provided with the repository.

\end{document}